\documentclass[letterpaper]{article}
\usepackage{aaai2027}
\usepackage[hyphens]{url}
\usepackage{graphicx}
\usepackage{natbib}
\usepackage{caption}
\usepackage{amsmath}
\usepackage{amssymb}
\usepackage{booktabs}
\usepackage{multirow}
\usepackage{array}
\usepackage{tabularx}
\usepackage{algorithm}
\usepackage{algorithmic}
\usepackage{hyperref}

\makeatletter
\AtEndDocument{%
  \immediate\write\@auxout{\string\newlabel{main:table-count}{{\arabic{table}}{}}}%
  \immediate\write\@auxout{\string\newlabel{main:figure-count}{{\arabic{figure}}{}}}%
  \immediate\write\@auxout{\string\newlabel{main:equation-count}{{\arabic{equation}}{}}}%
}
\makeatother

\title{RelGraph-Judge: Verifying Inter-Claim Relations for\\Long-Form Factuality Evaluation}

\author{
    Shubo Zhang\textsuperscript{\rm 1*},
    Zhengyi Zhao\textsuperscript{\rm 1*},
    Binyang Li\textsuperscript{\rm 2},
    Kam-Fai Wong\textsuperscript{\rm 1}
}
\affiliations{
    \textsuperscript{\rm 1}The Chinese University of Hong Kong\\
    \textsuperscript{\rm 2}University of International Relations\\
    szhang@se.cuhk.edu.hk
}

\begin{document}

\maketitle

\begin{abstract}
Large language models generate fluent long-form answers, but these answers often contain factual errors. Most factuality evaluators decompose a response into atomic claims and verify each claim independently against retrieved evidence. This approach detects incorrect facts but misses incorrect connections between facts that are individually supported. We define such an unsupported connection as a \emph{relational hallucination}. We introduce \textbf{RelGraph-Judge}, a factuality evaluator that represents a response as a typed graph of span-grounded claims and expressed relations, spanning seven verifiable relation types such as causal, temporal, and identity. RelGraph-Judge converts each relation into a self-contained proposition and verifies claim and relation propositions separately, allowing it to distinguish claim errors from relation errors. To control retrieval cost, a graph-guided scheduler prioritizes highly connected units and reuses evidence across related units only when a coverage checker finds sufficient information for the target proposition. Otherwise, the system retrieves new evidence. We evaluate RelGraph-Judge on four complementary factuality benchmarks under a matched backbone, audit its relation predictions on a human-annotated subset of naturally generated responses, and use a separate LongFact set for efficiency analysis. RelGraph-Judge achieves a score MAE of 1.07 points against human $F1@K'$ on FaStFact-Bench and 84.29\% pairwise accuracy on RelPerturb. Coverage-constrained evidence reuse cuts search queries by 27.90\% over retrieving independently for every unit, while the reported quality differences are not statistically significant. These results indicate that explicit relation verification can improve factuality evaluation while controlling the additional cost.
\end{abstract}

\section{Introduction}

Large language models (LLMs) generate fluent long-form answers for question answering, biography writing, and other knowledge-intensive tasks, but fluency does not ensure factual correctness~\cite{ji-etal-2023-hallucination,huang-etal-2024-hallu}. Existing evaluators can find an incorrect entity or event yet miss false connections between correct facts. Consider: \emph{``Albert Einstein was awarded the 1921 Nobel Prize in Physics and moved permanently to the United States in 1933. He received the prize because of this move.''} Both events are correct, but the move occurred twelve years after the prize, so the causal relation is false. We call this error a \emph{relational hallucination}: an unsupported causal, temporal, precondition, subevent, comparative, attribution, or identity relation between claims.

The same error can occur without an explicit connective. A biography may combine one person's supported birth date with another person's supported career event under the same name. The sentences imply that both facts describe one individual, although no person has both properties. Checking each sentence separately finds supporting evidence on different pages. The repeated name or pronoun creates a false identity relation. Relation verification must therefore cover both discourse connectives and reference links across sentences.

Most long-form factuality evaluators use a decompose-then-verify pipeline: they extract atomic claims, retrieve evidence, verify each claim independently, and aggregate the verdicts~\cite{min-etal-2023-factscore,wei-etal-2024-longfact,chern-etal-2023-factool}. Although atomic decomposition simplifies checking, it removes connections between claims. In the example above, dropping ``because of'' leads a flat evaluator to support both events and give a high score to a false explanation.

Recent methods partly address this problem. D-FActScore groups claims by entity and detects biographies that mix facts about different people~\cite{chiang-lee-2024-merging}. SelfElicit uses a knowledge hypergraph to preserve context during hallucination detection~\cite{liu-etal-2025-selfelicit}, while VeriFact refines incomplete facts and retains relational information during extraction~\cite{liu-etal-2025-verifact}. These methods improve entity consistency, contextual reasoning, or fact completeness, but they do not generally turn each expressed relation into a separate proposition with its own evidence and verdict. They therefore do not directly separate a failed content claim from a failed connection.

This distinction matters for scoring and error analysis. A single score hides whether a model states a false fact or incorrectly connects supported facts. These errors require different fixes: better factual knowledge for a wrong entity or date, and better cross-claim composition for a false causal, temporal, or identity relation. Separate claim and relation verdicts expose the difference and tie each decision to evidence.

Explicit relation verification must meet three conditions. First, each relation must be grounded in the response so that the evaluator does not add an unstated relation. Second, a type label such as \textsc{Causal} is not enough for retrieval; a self-contained proposition must state both arguments and their direction. Third, claim and relation truth must remain separate. Refuting ``$c_i$ caused $c_j$'' does not refute either endpoint, so claims and relations must be verified independently without propagating labels through the graph.

Explicit relation verification also raises cost. A response with $m$ claims and $n$ relations has $m+n$ units, making independent retrieval expensive. Some evidence is shared: a passage for a relation may cover its endpoints, while evidence for a central claim may cover several incident relations. Yet graph adjacency alone cannot justify reuse. Connected units may need different sources, and a relevant passage may not decide the target relation. Evidence should be reused only when it contains enough information for the current unit.

We address these problems with \textbf{RelGraph-Judge}. It extracts atomic claims and seven expressed relation types into a typed graph: causal, temporal, precondition, subevent, comparative, attribution, and identity. The first six types require a connective or direct linguistic construction; identity may also be expressed through names or referring expressions, which helps detect entity mixing. Each relation is written as a self-contained proposition for search and verification. The graph orders evidence acquisition: highly connected units are processed first, and evidence may pass to a neighboring unit. A separate coverage checker allows reuse only when the evidence can support or refute the target unit. Thus, the graph proposes reuse, but the evidence determines each verdict. RelGraph-Judge returns separate claim and relation scores with an evidence-grounded diagnostic report.

We test whether explicit relation verification improves evaluator accuracy and whether controlled reuse reduces retrieval. On FActScore-Bio, RelGraph-Judge reaches 92.63 support-label macro-F1, 1.84 points above the strongest baseline. On AmbigBio, which mixes facts about different people with the same name, it reaches 0.86 Pearson correlation with human D-FActScores, an improvement of 0.08. On FaStFact-Bench, its scaled mean absolute error ($\times100$) against human $F1@K'$ is 1.07. On RelPerturb, whose matched versions keep the same endpoint claims and change one relation, it reaches 84.29 pairwise accuracy, 19.56 points above the strongest baseline. A separate human annotation of naturally generated FaStFact responses measures relation extraction, typing, grounding, and verdict accuracy without relying on controlled perturbations. On LongFact, coverage-constrained reuse lowers search queries from 25.84 to 18.63 per response, a 27.90\% reduction over independent retrieval for every unit, with no significant change in the reported quality metrics. Ablations test relation typing, evidence coverage, reuse, and evidence grounding. 
% Paired experiments across three judge models test whether the gains depend on the backbone.

% We study accuracy across judge and response-generator families, the graph and retrieval components behind the gain, and whether evidence reuse reduces cost without lowering accuracy. We report these results separately.

Our main contributions are:
\begin{itemize}
    \item We define relational hallucination as an unsupported relation between claims and build a span-grounded graph for causal, temporal, precondition, subevent, comparative, attribution, and identity relations.
    \item We propose a graph-guided evidence scheduler that processes highly connected units first and reuses neighboring evidence only after a coverage check.
    \item We evaluate claim accuracy, controlled and naturally occurring relation errors, retrieval cost, and graph quality. The results show when relation verification helps and which components produce the gains.
\end{itemize}

\section{Related Work}

\paragraph{Long-Form Factuality Evaluation.}
Reference-based factuality metrics evaluate consistency with a source document using entailment, question answering, or graph representations~\cite{laban-etal-2022-summac,fabbri-etal-2022-qafacteval,ribeiro-etal-2022-factgraph}. Open-ended generation instead requires external evidence. FActScore measures the proportion of atomic claims supported by a knowledge source~\cite{min-etal-2023-factscore}. SAFE applies search-augmented verification to long answers~\cite{wei-etal-2024-longfact}. FacTool and SelfCheckGPT provide tool-based and sampling-based alternatives~\cite{chern-etal-2023-factool,manakul-etal-2023-selfcheckgpt}. These methods are strong atomic-claim baselines, but atomic decomposition can remove relations between claims. D-FActScore shows one result of this problem: facts about different entities can be individually correct but form a false biography when combined~\cite{chiang-lee-2024-merging}. VeriFact retains complex relational information and builds reference facts to evaluate incomplete or missing content~\cite{liu-etal-2025-verifact}. Our method covers several relation types, converts each extracted relation into a separate verification unit, and returns a relation-specific verdict.

\paragraph{Relation and Discourse Structure.}
A long line of work extracts relations between text units. Discourse parsing labels connectives and their arguments, for example under the PDTB framework~\cite{prasad-etal-2008-pdtb}, and dependency- or discourse-based decomposition has been used to structure summaries and claims~\cite{goyal-durrett-2021-deparse}. Event-relation extraction annotates causal, temporal, and subevent links between events, as in MAVEN-ERE~\cite{wang-etal-2022-maven}, which we reuse as a controlled source for RelPerturb. Fact-verification benchmarks such as FEVER pair a claim with retrieved evidence and a veracity label~\cite{thorne-etal-2018-fever}, and editing methods verify and revise individual claims against evidence~\cite{zhao-etal-2023-verifyedit}. RelGraph-Judge differs in that it does not treat relation extraction as the end task: each extracted relation is verbalized into a self-contained proposition, retrieved for, and given its own evidence-grounded veracity verdict, so a discourse or event link becomes a checkable factuality unit rather than a label.

\paragraph{Structured and Retrieval-Augmented Verification.}
Several systems use structure or iterative retrieval for factual reasoning. FactGraph encodes source--summary structure for reference-based consistency~\cite{ribeiro-etal-2022-factgraph}. SelfElicit constructs a knowledge hypergraph to organize context for long-form hallucination detection~\cite{liu-etal-2025-selfelicit}. IRCoT, FLARE, Self-RAG, and Search-o1 interleave reasoning with evidence acquisition~\cite{trivedi-etal-2023-ircot,jiang-etal-2023-flare,asai-etal-2024-selfrag,li-etal-2025-searcho1}. These methods show that structure and adaptive search are useful. RelGraph-Judge uses structure for a different purpose. Its nodes and edges define the factual units to verify, and its scheduler uses their connections to propose evidence reuse. A coverage check still decides whether the proposed evidence is sufficient. This graph also differs from Tree of Thoughts and Graph of Thoughts, whose nodes are reasoning states rather than claims in the response~\cite{yao-etal-2023-tot,besta-etal-2024-got}. Two recent evaluators are closest to ours. SelfElicit organizes context in a hypergraph, while VeriFact retains relational information to build more complete reference facts~\cite{liu-etal-2025-selfelicit,liu-etal-2025-verifact}. Neither reports a separate evidence-backed verdict for each typed relation. In contrast, RelGraph-Judge verifies each typed relation as a separate proposition and gates evidence reuse with a coverage check rather than graph adjacency alone.

\section{Methodology}

\begin{figure*}[t]
\centering
\includegraphics[width=0.995\linewidth]{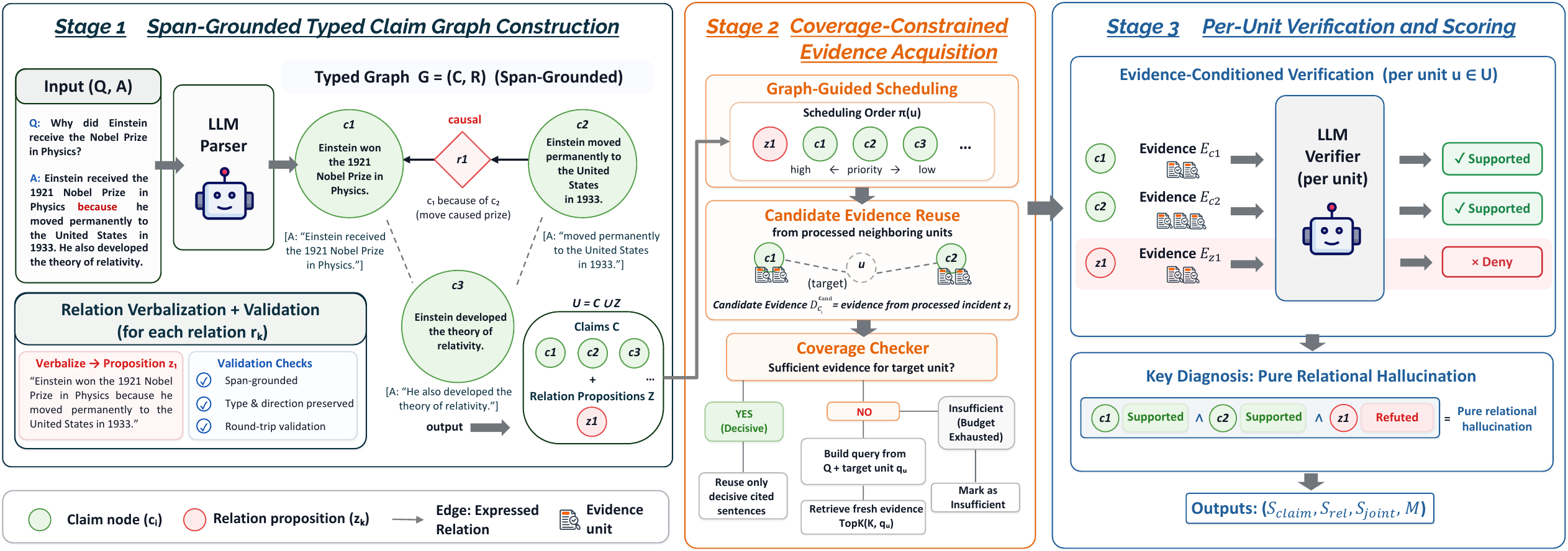}
\caption{Overview of RelGraph-Judge. Stage~1 constructs a span-grounded typed claim graph and propositions for expressed relations. Stage~2 schedules units and reuses neighbor evidence only after a coverage check; otherwise, fresh retrieval is budget-limited. Stage~3 independently verifies each unit and reports claim, relation, and joint scores. The example is a pure relational hallucination: supported claims linked by a refuted causal proposition.}
\label{fig:overview}
\end{figure*}

Figure~\ref{fig:overview} summarizes the three stages of \textbf{RelGraph-Judge}: (1) span-grounded claim graph construction, (2) coverage-constrained evidence acquisition, and (3) per-unit verification and scoring. Claims and relation propositions are verified separately. The graph defines the verification units and guides evidence reuse, but it does not determine verdicts.

\subsection{Problem Formulation}
\label{sec:formulation}

Given a query $Q$, a long-form response $A$, an evidence corpus $K$, and a retrieval budget $B$, the evaluator returns an atomic-claim score $S_{\mathrm{claim}}$, a relation score $S_{\mathrm{rel}}$, a joint score $S_{\mathrm{joint}}$, and an evidence-grounded report $\mathcal{M}$:
\begin{equation}
    \mathcal{F}(Q,A,K;B) \rightarrow
    (S_{\mathrm{claim}},S_{\mathrm{rel}},S_{\mathrm{joint}},\mathcal{M}).
\end{equation}
Within each run, four schema-constrained prompts use the same instruction-tuned backbone: $\rho_g$ for graph extraction, $\rho_z$ for relation verbalization and validation, $\rho_c$ for evidence coverage, and $\rho_v$ for verification. Each prompt returns JSON under a fixed schema; their outputs and failure rules remain separate.

\subsection{Stage 1: Span-Grounded Typed Claim Graph}

\paragraph{Content Claims.}
We first extract a set of self-contained atomic content claims $\mathcal{C}=\{c_i\}_{i=1}^{m}$. Each claim is paired with its source span in $A$:
\begin{equation}
    c_i=(x_i,s_i),
\end{equation}
where $x_i$ is the normalized claim and $s_i=(\ell_i,r_i)$ gives its character offsets. A claim is kept only if the offsets identify a nonempty span and $x_i$ is faithful to that span; otherwise, it is discarded. Faithful normalization neither adds nor changes information in the span.

\paragraph{Expressed Relations.}
The parser then constructs a directed typed multigraph $\mathcal{G}=(\mathcal{C},\mathcal{R})$. A relation
\begin{equation}
    r_k=(i,j,t_k,s_k^r)
\end{equation}
connects endpoint claims $c_i$ and $c_j$, has type $t_k$, and is anchored to one or more response spans $s_k^r$. Each $s_k^r$ must contain the connective, construction, or referring expression that states the relation. We use the following inventory:
\begin{equation}
\begin{aligned}
\mathcal{T}=\{&\mathsf{causal},\mathsf{temporal},\mathsf{precondition},\\
&\mathsf{subevent},\mathsf{comparative},\mathsf{attribution},\\
&\mathsf{identity}\}.
\end{aligned}
\end{equation}
\textsc{Causal} covers cause or enablement, \textsc{Temporal} event order, overlap, or containment, \textsc{Precondition} that one event is required for another, \textsc{Subevent} part--whole event structure, \textsc{Comparative} ordering or magnitude, and \textsc{Attribution} statement--source links. These six types require a connective or a construction that names both arguments and states the relation directly. Directional edges follow fixed source-to-target conventions: cause to effect, earlier to later, containing event to contained event, required event to dependent event, subevent to containing event, first compared item to second, and statement to source; temporal overlap and identity use response order. We use \textsc{Precondition} instead of broad conditionals because an if--then statement need not express a factual relation. We exclude general contrast because words such as ``but'' often do not express a verifiable relation. An \textsc{Identity} edge is added only when repeated names or referring expressions indicate that two claims describe the same entity. To keep the graph sparse, each claim links only to the nearest earlier claim with the same textual referent; transitive pairs are omitted. The parser does not infer relations from world knowledge or topical similarity. The graph may be disconnected or cyclic and may contain parallel typed edges.

\paragraph{Relation Propositions.}
Each edge is converted into a self-contained proposition that can receive its own query and verdict:
\begin{equation}
    z_k=\phi_{t_k}(c_i,c_j,s_k^r;\rho_z),
    \qquad \mathcal{Z}=\{z_k\}_{k=1}^{n}.
\end{equation}
For example, a causal edge from Event~2 (cause) to Event~1 (effect) can produce ``Event~1 occurred because of Event~2.'' An identity edge can produce ``The person described in Claim~1 and Claim~2 is the same individual.'' The complete verification set is $\mathcal{U}=\mathcal{C}\cup\mathcal{Z}$.

Before accepting $z_k$, we require span-grounded endpoints and relations, preservation of the arguments, type, and direction, and round-trip recovery of $(i,j,t_k)$. A failed relation is repaired once and discarded after a second failure. These checks test fidelity to the response; Stage~3 tests factual truth. If graph extraction fails schema validation, valid atomic claims are retained for flat verification.

\subsection{Stage 2: Coverage-Constrained Evidence Acquisition}

Evidence may cover adjacent claims and relations, so Stage~2 tests reuse before issuing a new query. Each retrieved passage is split into numbered sentences, and $D_u$ denotes the evidence sentences available for unit $u$. For each claim $c_i$, let $d(c_i)=\deg_{\mathcal{G}}(c_i)$. For the proposition $z_k$ induced by $r_k=(i,j,t_k,s_k^r)$, we define its scheduling score as the mean degree of its endpoint claims:
\begin{equation}
    d(z_k)=\frac{d(c_i)+d(c_j)}{2}.
\end{equation}

We set $p(c_i)=\ell_i$ and set $p(z_k)$ to the earliest start offset in $s_k^r$; $\iota(u)$ is the stable index assigned after validation. We process units in ascending lexicographic order of
\begin{equation}
    \pi(u)=\bigl(-d(u),-\mathbb{I}[u\in\mathcal{Z}],p(u),\iota(u)\bigr).
\end{equation}
This fixed rule processes highly connected units first and gives relation propositions priority when degrees are equal. The scheduler processes units in descending order of scheduling score and gives relation propositions priority when scores are equal. When the endpoint claims have different degrees, the relation proposition is scheduled between them. It can consider evidence from the earlier claim and make its own evidence available to the later claim. Each reuse decision is subject to the target unit's coverage check.

For a unit $u$, let $\mathcal{N}_{\mathcal{U}}(u)$ contain its incident verification units: a relation proposition is adjacent to its endpoint claims, and a claim is adjacent to its incident relation propositions. Evidence from processed neighbors forms
\begin{equation}
    D_u^{\mathrm{cand}}=
    \bigcup_{v\in\mathcal{N}_{\mathcal{U}}(u),\,v\prec_{\pi}u}D_v.
\end{equation}
Because $D_v$ may contain retrieved or previously reused sentences, evidence may pass across multiple edges, but each target requires its own coverage decision.
After duplicate sentences are removed, an empty $D_u^{\mathrm{cand}}$ yields zero coverage without an LLM call. Otherwise, the coverage checker returns a binary decision and the identifiers of the decisive sentences:
\begin{equation}
    g_{\mathrm{cov}}(u,D_u^{\mathrm{cand}};\rho_c)
    \rightarrow (a_u,I_u),\qquad a_u\in\{0,1\}.
\end{equation}
We set $a_u=1$ only when the cited sentences are sufficient to support or refute $u$; topical relevance alone is not sufficient. In this case, we reuse only those sentences: $D_u=D_u^{\mathrm{cand}}[I_u]$. Otherwise, we form $q_u$ by concatenating $Q$ with the text of $u$ and retrieve $D_u=\operatorname{TopK}_{K}(q_u,k)$. Budget $B$ counts these retrieval calls per response; each returns up to $k$ passages from $K$, and LLM calls do not consume $B$. If $B$ is exhausted, a unit without sufficient evidence receives an \textsc{Insufficient} verdict.

\subsection{Stage 3: Per-Unit Verification and Scoring}
\label{sec:stage3}

For each unit with nonempty evidence, the verifier makes a separate evidence-conditioned call and returns a label, cited sentences, and a short rationale:
\begin{equation}
    g_{\mathrm{ver}}(u,D_u;\rho_v)
    \rightarrow (y_u,I_u^{v},h_u),
\end{equation}
where $y_u\in\{\mathsf{S},\mathsf{R},\mathsf{I}\}$ denotes \textsc{Supported}, \textsc{Refuted}, or \textsc{Insufficient}. A \textsc{Supported} or \textsc{Refuted} output is accepted only if $I_u^v$ identifies a sentence in $D_u$ that the verifier marks as direct support or refutation; otherwise, the label becomes \textsc{Insufficient}. The rationale $h_u$ cannot replace cited evidence.

Claim and relation truth are separate: refuting a relation does not refute either endpoint. A \emph{pure relational hallucination} occurs when both endpoints are supported but their relation is refuted:
\begin{equation}
H_{\mathrm{rel}}(r_k)=\mathbb{I}
[y_{c_i}=\mathsf{S}\land y_{c_j}=\mathsf{S}\land y_{z_k}=\mathsf{R}].
\end{equation}

We report atomic, relational, and joint support rates:
\begin{align}
S_{\mathrm{claim}} &= \frac{1}{m}\sum_{c_i\in\mathcal{C}}
\mathbb{I}[y_{c_i}=\mathsf{S}],\\
S_{\mathrm{rel}} &= \frac{1}{n}\sum_{z_k\in\mathcal{Z}}
\mathbb{I}[y_{z_k}=\mathsf{S}],\\
S_{\mathrm{joint}} &= \frac{1}{m+n}\sum_{u\in\mathcal{U}}
\mathbb{I}[y_u=\mathsf{S}].
\end{align}
Both \textsc{Refuted} and \textsc{Insufficient} count as unsupported. The report $\mathcal{M}$ also records refutation, insufficient, and conditional support rates. The conservative scores remain primary so that missing evidence is not rewarded. When $n=0$, $S_{\mathrm{rel}}$ is not applicable and $S_{\mathrm{joint}}=S_{\mathrm{claim}}$. If no valid content claim is extracted, all scores are not applicable and $\mathcal{M}$ records an extraction failure. Otherwise, $\mathcal{M}$ links each unit to its source span, type, verdict, evidence, and rationale.

\begin{algorithm}[t]
\caption{RelGraph-Judge}
\label{alg:relgraph}
\begin{algorithmic}[1]
\REQUIRE Query $Q$, response $A$, corpus $K$, budget $B$
\ENSURE $S_{\mathrm{claim}},S_{\mathrm{rel}},S_{\mathrm{joint}},\mathcal{M}$
\STATE $\mathcal{G}=(\mathcal{C},\mathcal{R})\leftarrow\textsc{ExtractAndValidate}(Q,A)$
\STATE $\mathcal{Z}\leftarrow\textsc{VerbalizeAndValidate}(\mathcal{C},\mathcal{R})$
\STATE $\mathcal{U}\leftarrow\mathcal{C}\cup\mathcal{Z}$; sort $\mathcal{U}$ by ascending $\pi$
\FOR{each $u\in\mathcal{U}$ in order}
    \STATE $D_u^{\mathrm{cand}}\leftarrow\bigcup_{v\in\mathcal{N}_{\mathcal U}(u),\,v\prec_\pi u}D_v$
    \STATE $(a_u,I_u)\leftarrow\textsc{Coverage}(u,D_u^{\mathrm{cand}})$
    \IF{$a_u=1$}
        \STATE $D_u\leftarrow D_u^{\mathrm{cand}}[I_u]$
    \ELSIF{budget remains}
        \STATE $q_u\leftarrow\textsc{MakeQuery}(Q,u)$
        \STATE $D_u\leftarrow\operatorname{TopK}_{K}(q_u,k)$; decrement $B$
    \ELSE
        \STATE $D_u\leftarrow\emptyset$
    \ENDIF
    \IF{$D_u=\emptyset$}
        \STATE $y_u\leftarrow\mathsf{I}$; $I_u^v\leftarrow\emptyset$; $h_u\leftarrow\textsc{NoEvidence}$
    \ELSE
        \STATE $(y_u,I_u^v,h_u)\leftarrow\textsc{Verify}(u,D_u)$
    \ENDIF
\ENDFOR
\STATE Compute the three scores and evidence-grounded report $\mathcal{M}$
\RETURN $S_{\mathrm{claim}},S_{\mathrm{rel}},S_{\mathrm{joint}},\mathcal{M}$
\end{algorithmic}
\end{algorithm}

\section{Experiments}

\label{sec:experiments}

We organize the evaluation around two main questions. \textbf{RQ1 (Effectiveness and generalization)} asks whether RelGraph-Judge better matches human judgments, detects relational errors that claim-only evaluators miss, and remains effective across judge and response-generator families. \textbf{RQ2 (Mechanism and efficiency)} asks which graph and retrieval components produce the gain, whether coverage-constrained reuse improves the accuracy--cost trade-off, and whether the extracted graphs are faithful. This separates the main quality claim from the analysis of why the method works.

\subsection{Experimental Setup}

\begin{table*}[t]
\centering
{\small
\setlength{\tabcolsep}{4pt}
\begin{tabular}{lcccc}
\toprule
\textbf{Method} & \textbf{FActScore-Bio} & \textbf{FaStFact-Bench} & \textbf{AmbigBio} & \textbf{RelPerturb} \\
& Supp-F1 $\uparrow$ & MAE$_{100}$ $\downarrow$ & Human $r$ $\uparrow$ & PairAcc $\uparrow$ \\
\midrule
FActScore \cite{min-etal-2023-factscore}              & 87.42 & 3.84 & 0.45 & 51.25 \\
SAFE \cite{wei-etal-2024-longfact}                    & 88.16 & 2.76 & 0.49 & 54.82 \\
D-FActScore \cite{chiang-lee-2024-merging}            & 87.91 & 3.21 & \underline{0.78} & 58.21 \\
SelfElicit \cite{liu-etal-2025-selfelicit}             & 89.38 & 2.43 & 0.67 & 61.96 \\
VeriFact \cite{liu-etal-2025-verifact}                 & 90.27 & 1.79 & 0.71 & \underline{64.73} \\
FaStFact \cite{wan-etal-2025-fastfact}                 & \underline{90.79} & \underline{1.42} & 0.54 & 57.68 \\
\midrule
Ours, claim-only                                      & 91.86 & 1.36 & 0.52 & 52.14 \\
\textbf{RelGraph-Judge (Ours)}                        & \textbf{92.63}$^{\dagger}$ & \textbf{1.07}$^{\ddagger}$ & \textbf{0.86}$^{\dagger}$ & \textbf{84.29}$^{\ddagger}$ \\
95\% CI & {\small [92.0, 93.2]} & {\small [0.92, 1.23]} & {\small [0.81, 0.90]} & {\small [81.8, 86.7]} \\
\bottomrule
\end{tabular}
}
\caption{Main results under the matched GPT-5.4 protocol. FActScore-Bio evaluates claim verdicts; the other tracks use $S_{\mathrm{joint}}$, and claim-only uses $S_{\mathrm{claim}}$. MAE$_{100}$ is 100 times the error against human $F1@K'$, and F1 and PairAcc use a 0--100 scale. Bold marks the best result and underline the strongest published baseline. The final row gives 95\% paired cluster-bootstrap intervals. Markers show Holm-corrected improvements over that baseline: $^{\ddagger}$ $p<0.001$, $^{\dagger}$ $p<0.05$.}
\label{tab:main}
\end{table*}

\paragraph{Datasets.}
We use four tracks with different roles. \textbf{FActScore-Bio} \cite{min-etal-2023-factscore} provides fixed human claims and support labels, allowing verification on common units. \textbf{AmbigBio} \cite{chiang-lee-2024-merging} uses 300 ambiguous-name biographies with human D-FActScores, 100 from each of three generators, to test identity errors. \textbf{FaStFact-Bench} \cite{wan-etal-2025-fastfact}, our main end-to-end track, contains 400 human-annotated responses to 100 prompts drawn evenly from five source benchmarks and answered by four released generators; we use these responses without regeneration. \textbf{RelPerturb} is the controlled seven-type relation track described below. We use the 80 human-labeled LongFact responses in FaStFact-Bench for accuracy--cost analysis \cite{wei-etal-2024-longfact}. Raw cost uses 75 disjoint LongFact prompts balanced across the Concepts and Objects subsets and stratified over 38 topics; four released generators yield 300 frozen responses.

\paragraph{Controlled relation diagnostic.}
Existing benchmarks do not provide balanced labels for all seven relation types. We therefore construct \textbf{RelPerturb} with 700 matched pairs. The two responses in each pair contain the same individually supported endpoint claims and differ in one explicit relation, so pairwise accuracy measures relation sensitivity while controlling endpoint truth. The seven types draw from MAVEN-ERE, Wikidata, Quotebank, and AmbigBio, with source-group splits to prevent leakage. 

\paragraph{Natural relation audit.}
To test graph fidelity on natural outputs, \textbf{FaStFact-Rel} annotates 140 unmodified FaStFact-Bench responses for relation spans, endpoints, types, directions, and evidence-grounded verdicts. This set is not used for prompt development, threshold selection, or model ranking.

\paragraph{Metrics and score mapping.}
FActScore-Bio uses support-label macro-F1, AmbigBio uses Pearson correlation with human D-FActScore, FaStFact-Bench uses mean absolute error against human $F1@K'$ multiplied by 100, and RelPerturb uses pairwise accuracy. FActScore-Bio evaluates the claim verdicts on its fixed benchmark claims; the other three tracks use $S_{\mathrm{joint}}$, and the claim-only variant has $S_{\mathrm{claim}}=S_{\mathrm{joint}}$. On FActScore-Bio, relation structure may guide evidence acquisition, but relation units are excluded because the benchmark labels only the fixed claims. RelPerturb pairwise accuracy assigns one point when $s(A^+)>s(A^-)$, half a point for a tie, and zero otherwise; its development split is used only when a discrete threshold is required. FaStFact-Rel reports relation extraction precision, recall, and F1, type accuracy, and verdict macro-F1 after span-based matching.

\paragraph{Evidence access.}
All systems share the same evidence source, cache, and query budget within each dataset. We use frozen Wikipedia pages for FActScore-Bio and AmbigBio, BM25 over the source documents for RelPerturb, and cached web searches for FaStFact-Bench and LongFact. Each query returns up to five passages of at most 512 tokens each.

\paragraph{Baselines.}
We compare with \textbf{FActScore} \cite{min-etal-2023-factscore}, \textbf{SAFE} \cite{wei-etal-2024-longfact}, \textbf{D-FActScore} \cite{chiang-lee-2024-merging}, \textbf{SelfElicit} \cite{liu-etal-2025-selfelicit}, \textbf{VeriFact} \cite{liu-etal-2025-verifact}, and \textbf{FaStFact} \cite{wan-etal-2025-fastfact}. We also include a claim-only version of RelGraph-Judge in the main table. It keeps our prompts, verifier, and retrieval implementation but removes relation propositions.

\paragraph{Matched backbone protocol.}
In the main comparison, every LLM-driven component uses the shared GPT-5.4 snapshot (\texttt{gpt-5.4-2026-03-05}; API alias \texttt{gpt-5.4}) \cite{openai-2026-gpt54}. Each method keeps its published decomposition, query construction, aggregation rule, decision threshold, and non-LLM components. For robustness checks, we replace the judge throughout each pipeline while holding responses, evidence sources, prompts, and budgets fixed.

\paragraph{Statistical testing.}
We use paired cluster bootstrap confidence intervals and paired randomization tests, with Holm correction within each dataset.

\subsection{Main Results}
\label{sec:main-results}

Table~\ref{tab:main} compares all methods with GPT-5.4 as the shared judge. RelGraph-Judge has the best point estimate on all four tracks. Compared with claim-only, relation verification raises RelPerturb PairAcc from 52.14 to 84.29 and AmbigBio correlation from 0.52 to 0.86, while reducing FaStFact-Bench MAE from 1.36 to 1.07. The smaller FActScore-Bio gain, from 91.86 to 92.63 F1, is consistent with the larger gains on tracks that include relation-dependent errors. Against the strongest published baseline, the gains remain significant after Holm correction: $p<0.001$ on FaStFact-Bench and RelPerturb, and $p<0.05$ on FActScore-Bio and AmbigBio.

Compared with claim-only, RelGraph-Judge raises RelPerturb PairAcc from 51.61 to 82.54 with Claude Opus 4.5~\cite{anthropic-2025-claude-opus45} and from 50.89 to 78.07 with Qwen3-Next~\cite{qwen-2025-qwen3next}. On FaStFact-Bench, it reduces MAE$_{100}$ by 0.24--0.34 points relative to claim-only across the four response generators.

\subsection{Relation-Type Diagnostics}
\label{sec:relation-diagnostics}

\begin{figure}[t]
\centering
\includegraphics[width=\columnwidth]{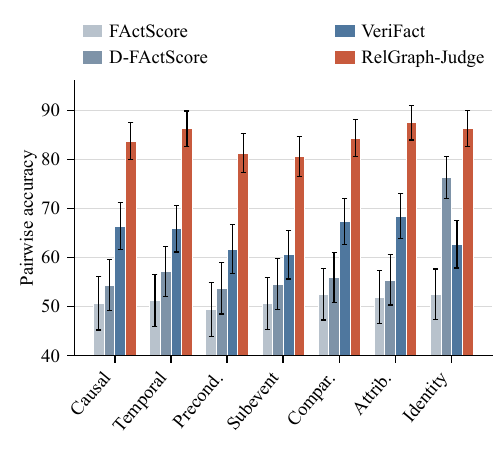}
\caption{Pairwise accuracy by RelPerturb relation type with 95\% cluster-bootstrap confidence intervals. Each type has 80 test pairs.}
\label{fig:relation-types}
\end{figure}

Figure~\ref{fig:relation-types} reports pairwise accuracy for each RelPerturb type. Positive and negative versions contain the same endpoint-claim multiset, so endpoint truth alone cannot solve the task. The scores range from 80.63 on subevent relations to 87.50 on attribution relations. All seven types exceed 80, and the 6.87-point range indicates that the gain is not confined to one relation family.

\begin{figure}[t]
\centering
\includegraphics[width=\columnwidth]{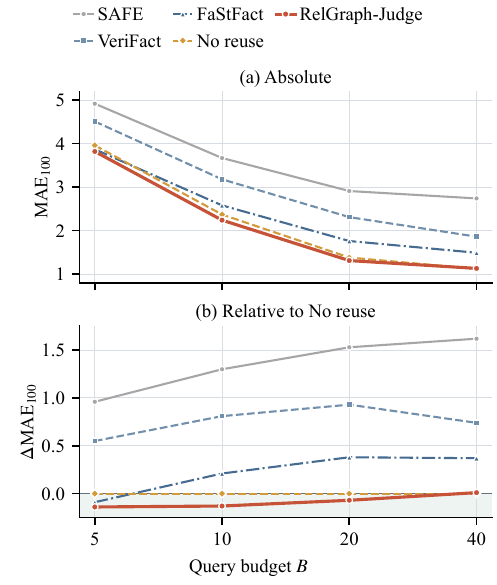}
\caption{Budget sensitivity on 80 human-labeled FaStFact-Bench responses. Panel (a) shows MAE$_{100}$ against human $F1@K'$. Panel (b) subtracts the error of No reuse at each budget. Negative values indicate lower error.}
\label{fig:budget-sensitivity}
\end{figure}

\subsection{Natural Relation Diagnostics}
\label{sec:natural-relations}

Table~\ref{tab:natural-relations} tests graph extraction and relation verdicts on 140 unmodified responses. We compare the full model with generic edges and a variant without span and round-trip checks. Flat-score baselines are not applicable because they do not produce relation outputs.

\begin{table}[t]
\centering
{\small
\setlength{\tabcolsep}{2pt}
\begin{tabularx}{\columnwidth}{@{}>{\raggedright\arraybackslash}Xccccc@{}}
\toprule
\textbf{Variant} & \textbf{Rel-P} & \textbf{Rel-R} & \textbf{Rel-F1} & \shortstack{\textbf{Type}\\\textbf{Acc.}} & \shortstack{\textbf{Verdict}\\\textbf{F1}} \\
\midrule
Generic relation edges & 70.84 & 75.96 & 73.31 & -- & 69.42 \\
No span/round-trip checks & 76.38 & 82.71 & 79.42 & 83.64 & 75.86 \\
\textbf{RelGraph-Judge} & \textbf{88.73} & \textbf{84.61} & \textbf{86.62} & \textbf{91.28} & \textbf{85.47} \\
\bottomrule
\end{tabularx}
}
\caption{Natural relation audit on 140 unmodified FaStFact-Bench responses. Two annotators labeled each response independently before adjudication. All values are percentages. Extraction metrics use adjudicated span matching; Type Acc. is computed on matched relations, and Verdict F1 is macro-F1 over three verdicts.}
\label{tab:natural-relations}
\end{table}

The full model reaches 86.62 relation F1 and 85.47 verdict macro-F1. Without span and round-trip checks, these scores fall to 79.42 and 75.86; generic edges reduce them to 73.31 and 69.42. Thus, typed and span-grounded relations improve both graph extraction and relation verdicts.

\subsection{Component Ablations}
\label{sec:ablation}

Table~\ref{tab:ablation} separates the effects of relation representation, verification order, and evidence reuse.

\begin{table}[t]
\centering
{\small
\setlength{\tabcolsep}{2pt}
\begin{tabularx}{\columnwidth}{@{}>{\raggedright\arraybackslash}Xcccc@{}}
\toprule
\textbf{Variant} & \shortstack{\textbf{FaSt MAE}\\\textbf{($\times100$)} $\downarrow$} & \shortstack{\textbf{Ambig.}\\$\boldsymbol{r}$ $\uparrow$} & \shortstack{\textbf{Rel.}\\\textbf{PairAcc} $\uparrow$} & \textbf{Search} $\downarrow$ \\
\midrule
\textbf{Full model} & \textbf{1.07}$^{\phantom{\ddagger}}$ & \textbf{0.86}$^{\phantom{\ddagger}}$ & \textbf{84.29}$^{\phantom{\ddagger}}$ & 18.63$^{\phantom{\ddagger}}$ \\
\midrule
Claim-only (flat) & 1.36$^{\ddagger}$ & 0.52$^{\ddagger}$ & 52.14$^{\ddagger}$ & 15.24$^{\phantom{\ddagger}}$ \\
Generic relation edges & 1.29$^{\ddagger}$ & 0.73$^{\ddagger}$ & 71.96$^{\ddagger}$ & 17.58$^{\phantom{\ddagger}}$ \\
No identity edges & 1.15$^{\phantom{\ddagger}}$ & 0.61$^{\phantom{\ddagger}}$ & 78.36$^{\phantom{\ddagger}}$ & 17.92$^{\phantom{\ddagger}}$ \\
No span/round-trip & 1.22$^{\dagger}$ & 0.78$^{\dagger}$ & 76.43$^{\ddagger}$ & 19.11$^{\phantom{\ddagger}}$ \\
\midrule
Response order & 1.13$^{\phantom{\ddagger}}$ & 0.84$^{\phantom{\ddagger}}$ & 82.65$^{\phantom{\ddagger}}$ & 19.47$^{\phantom{\ddagger}}$ \\
Random order & 1.17$^{\phantom{\ddagger}}$ & 0.82$^{\phantom{\ddagger}}$ & 80.91$^{\phantom{\ddagger}}$ & 19.86$^{\phantom{\ddagger}}$ \\
\midrule
Blind reuse & 1.58$^{\phantom{\ddagger}}$ & 0.76$^{\phantom{\ddagger}}$ & 73.42$^{\phantom{\ddagger}}$ & \textbf{14.37}$^{\phantom{\ddagger}}$ \\
No reuse & 1.09$^{\phantom{\ddagger}}$ & 0.86$^{\phantom{\ddagger}}$ & 84.11$^{\phantom{\ddagger}}$ & 25.84$^{\ddagger}$ \\
\midrule
Shuffled evidence & 6.73$^{\ddagger}$ & 0.18$^{\ddagger}$ & 55.62$^{\ddagger}$ & 18.63$^{\phantom{\ddagger}}$ \\
\bottomrule
\end{tabularx}
}
\caption{Component ablations. Both order variants retain graph adjacency. Blind reuse skips the coverage check. Search reports mean queries per response on a separate set of 300 LongFact responses. Symbols indicate Holm-adjusted differences from the full model ($^{\dagger}p<0.05$, $^{\ddagger}p<0.001$). Unmarked entries report point estimates only.}
\label{tab:ablation}
\end{table}

\paragraph{Relation representation.}
Removing relation propositions reduces RelPerturb PairAcc by 32.15 points. PairAcc falls by 12.33 points with generic edges and by 7.86 points without span and round-trip checks. Removing identity edges lowers AmbigBio $r$ from 0.86 to 0.61. Shuffling evidence lowers PairAcc to 55.62 despite retaining the full graph.

\paragraph{Verification order.}
Processing a highly connected claim early makes its evidence available to several incident relations. To isolate the effect of scheduling, we fix the extracted propositions, graph neighborhoods, and coverage rule. We then process the same units in their order of appearance or in random order.

Relative to these two orders, graph-guided scheduling raises RelPerturb PairAcc by 1.64 and 3.38 points, respectively, and saves 0.84 and 1.23 queries per response on LongFact. All three schedules use graph adjacency to select candidate evidence.

\paragraph{Evidence reuse.}
Blind reuse skips the coverage check when evidence from a neighbor is available. It saves 4.26 queries per response on LongFact but lowers RelPerturb PairAcc by 10.87 points relative to the full model. On FaStFact-Bench, the coverage check authorizes reuse for 41.2\% of units, with 3.4 cited sentences per authorized unit on average. Only the cited sentences are shared. Each verdict is computed independently.

\subsection{Budget Sensitivity and Efficiency}
\label{sec:efficiency}

Figure~\ref{fig:budget-sensitivity} varies only the query budget while holding the responses and other settings fixed. Panel (a) reports absolute MAE$_{100}$. Panel (b) reports method MAE$_{100}$ minus No reuse MAE$_{100}$ at the same budget. For RelGraph-Judge, these differences are $-0.14$, $-0.13$, $-0.07$, and $+0.01$ at $B\in\{5,10,20,40\}$, respectively. As $B$ is a cap, the figure measures budget sensitivity, not realized cost.

Realized resource use is measured on the separate 300-response cost set. Table~\ref{tab:ablation} shows that coverage-constrained reuse reduces mean queries from 25.84 to 18.63 relative to No reuse.

\section{Conclusion}

RelGraph-Judge verifies claims and their expressed relations separately, exposing false connections between supported facts. Typed, span-grounded propositions improve relation verification. Graph-guided scheduling and target-specific coverage checks allow related units to share evidence while retaining independent verdicts.

\section*{Limitations}

RelGraph-Judge relies on LLM-based graph extraction and relation verbalization, so extraction and coverage errors may affect downstream scores. Its fixed inventory and English-focused evaluation leave out-of-schema, multilingual, and cross-domain relations open.

\bibliography{custom}

\end{document}